\documentclass[journal]{IEEEtran}

\usepackage[T1]{fontenc}
\usepackage{lmodern}
\usepackage{amsmath}
\usepackage{amssymb}
\usepackage{array}
\usepackage{booktabs}
\usepackage{textcomp}
\usepackage{url}
\usepackage{graphicx}
\usepackage[hidelinks]{hyperref}

\newcolumntype{L}[1]{>{\raggedright\arraybackslash}p{#1}}
\newcolumntype{C}[1]{>{\centering\arraybackslash}p{#1}}

\begin{document}

\title{Slate-ANN: A Scalable Locality-Aware Traversal Engine for Disk-Backed Approximate Nearest Neighbor Search}

\author{Anirudh Ganesh\\
Microsoft\\
\texttt{aniganesh@microsoft.com}%
\thanks{Manuscript prepared 2026. Source code and all measurement artifacts are available at \texttt{github.com/microsoft/Slate-ANN}.}}

\markboth{Preprint}{Slate-ANN: A Scalable Locality-Aware Traversal Engine}

\maketitle

\begin{abstract}
Approximate nearest-neighbor (ANN) search underpins retrieval-augmented generation, recommendation, and semantic search. The dominant method, the HNSW graph, is fast and accurate, but it assumes the graph and every full-precision vector sit in RAM. At a billion vectors that assumption becomes a memory wall of roughly 760~GB for a 128-dimensional \texttt{float32} corpus plus its graph, and RAM is the resource that dominates the bill in the cloud and the resource you cannot expand on a phone. We argue that mainstream ANN minimizes the wrong quantity. Graph search minimizes hops under an unstated assumption that every hop costs the same, which holds only when the data is resident. On a 7200-rpm disk a random seek and a sequential transfer of the same bytes differ by four to five orders of magnitude, so two search plans with equal hop counts can differ by more than $1000\times$ in wall-clock time. Slate-ANN is a disk-backed ANN engine written from scratch in Rust around a storage-aware cost model, $\mathrm{QueryCost} = \mathrm{TraversalCost} + \mathrm{StorageAccessCost} + \mathrm{DistanceComputationCost}$. Around that model it places a sequential block layout, an elevator (SCAN) I/O scheduler, a graph-aware relabeling pass, narrow on-disk value types (\texttt{float16} and \texttt{int8}), and a product-quantization fetch gate. On SIFT1M (one million 128-dimensional vectors) Slate keeps the graph resident at about 247~MB and streams \texttt{int8}-quantized exact vectors from disk at about 132~MB, reaching recall 0.97. FAISS HNSW holds everything in RAM at about 660~MB for recall 0.9988; FAISS IVF-PQ fits in about 90~MB but its recall caps at 0.589. We measure the storage penalty directly: the same query workload runs about $4000\times$ slower from a cold disk than from warm RAM, with identical traversal counters. The same economic argument extends to billion scale. It also applies on-device, where RAM is not merely costly but a hard capacity limit shared with the model, and where putting vectors on flash is what lets a retrieval index coexist with a multi-gigabyte local model at all.
\end{abstract}


\section{Introduction}
\IEEEPARstart{V}{ector} search has become infrastructure. Retrieval-augmented generation, recommendation, and semantic search all reduce to finding the nearest vectors to a query, and production indices now run into the billions.

The method most systems reach for is the HNSW graph. It gives recall near 99\% and low latency, and it does so by keeping the navigation graph and all of the full-precision vectors in memory. Its cost therefore scales with RAM. In a cloud instance that is the line item that hurts; on a laptop or phone it is a fixed budget you share with everything else.

This paper treats the problem as hardware-software co-design and economics rather than a recall contest. HNSW already reaches 99.9\% recall when it can afford the memory. The open question is different: can we reach about 98\% recall at a fraction of the RAM cost by putting vectors on cheap storage, without paying the naive disk penalty that makes disk-backed search slow?

The same problem shows up from the opposite direction on-device. A laptop or phone running a 3--8~B local model faces the same economics with the constraint inverted. RAM is fixed, small, and shared among the model weights, the KV cache, the operating system, and the application. There is no bigger box to rent. Putting the vector index on flash is the only way a retrieval corpus fits next to the model. The cloud framing saves money at scale; the on-device framing makes the use case possible at all. Both reduce to the same instruction: minimize the storage term.

The technical claim behind the engine is that storage latency is non-uniform and mainstream ANN ignores it. A random 7200-rpm seek takes roughly 8--12~ms; transferring the same few kilobytes sequentially once the head is in place takes tens of microseconds. That is four to five orders of magnitude. A planner that counts hops and treats each as equal-cost is optimizing a proxy that stops tracking latency the moment the data leaves RAM.

We make three claims in this introduction and test them in Section~\ref{sec:eval}.

\begin{itemize}
\item \textbf{C1.} RAM is the cost bottleneck of billion-scale ANN, and moving vectors to disk is the lever that changes the economics.
\item \textbf{C1$'$.} On-device, RAM is a hard capacity limit shared with the model, not just a cost bottleneck, so the same lever becomes a feasibility requirement rather than an optimization.
\item \textbf{C2.} Hop count is a poor predictor of latency once storage is non-uniform. Section~\ref{sec:storage} shows two runs with identical hop and seek counts differing by about $4000\times$ in latency.
\end{itemize}

\begin{figure}[t]
\centering
\includegraphics[width=0.95\columnwidth]{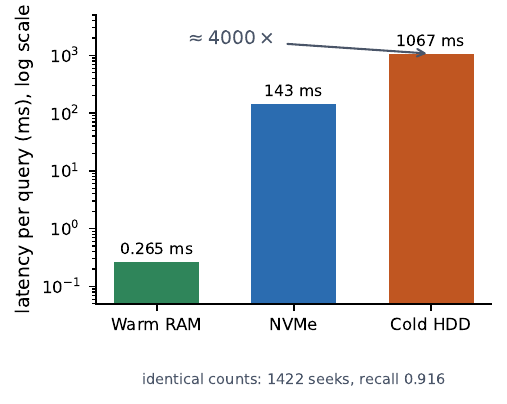}
\caption{The storage penalty, previewed.}
\label{fig:teaser}
\end{figure}

Figure~\ref{fig:teaser} previews the evidence: for one fixed query workload ($m{=}32$, $\mathrm{ef\_search}{=}64$), warm-RAM search runs at about 0.265~ms/query while the identical queries from a cold disk run at about 1068~ms/query, an approximately $4000\times$ gap at the same 1422 seeks and the same recall of 0.916. Table~\ref{tab:teaser} previews the economics: Slate's \texttt{int8} index occupies 361.7~MB at a modeled ${\sim}\$1.24$/month, against FAISS HNSW at ${\sim}660$~MB and ${\sim}\$2.26$/month, and FAISS IVF-PQ at ${\sim}90$~MB and ${\sim}\$0.31$/month but with recall capped at 0.589.

\begin{table}[t]
\centering
\caption{Footprint and modeled monthly cost, previewed.}
\label{tab:teaser}
\begin{tabular}{@{}lrrr@{}}
\toprule
System & Footprint & Recall & Modeled \$/mo \\
\midrule
Slate \texttt{int8} & 361.7~MB & 0.968 & 1.24 \\
FAISS HNSW & ${\sim}660$~MB & 0.999 & 2.26 \\
FAISS IVF-PQ & ${\sim}90$~MB & 0.589 & 0.31 \\
\bottomrule
\end{tabular}
\end{table}

\section{Related work}
We group prior systems by where they put the vectors, because that choice determines which cost term dominates.

\emph{In-memory graphs} (HNSW~\cite{malkov2020hnsw}, NSG) build a navigable small-world graph and keep it, and every vector, in RAM. They reach recall near 99\%. In terms of our cost model this is the degenerate case where $\mathrm{StorageAccessCost}$ is identically zero. We do not cite HNSW numbers; we run FAISS HNSW~\cite{johnson2019faiss} locally on the same box and the same SIFT1M, single query thread, and report the measured result.

\emph{Compressed indices} (FAISS IVF-PQ) shrink the index with product quantization so it fits in RAM. The trade is recall: once compression is aggressive, recall stops improving no matter how many lists you probe. We run FAISS IVF-PQ locally ($\mathrm{nlist}{=}4096$, $m{=}16$, $\mathrm{nbits}{=}8$); its recall caps at about 0.589 in our measurement.

\emph{Disk-specialized systems} are the closest prior art. DiskANN~\cite{subramanya2019diskann} co-locates each vector with its adjacency list in a single 4~KB SSD sector, so one small random read fetches both. This is tuned to the SSD, where a 4~KB random read is cheap. We call this design \emph{storage-specialized} rather than \emph{storage-aware}: it is optimized for one device's access granularity. On a spinning disk the per-node 4~KB random pattern is pathological, one seek per hop for a few kilobytes. The distinction between storage-aware and storage-specialized is the organizing idea of this paper. We build a DiskANN (Vamana) disk index on the same SIFT1M and the same machine. Its own build log confirms the co-located sector layout: ``5 nodes per 4 KiB sector, 772~B/node, degree 64''. Build took 304.4~s and the on-disk index is 1.98~GB. Section~\ref{sec:diskann} gives the head-to-head and the fair concessions to DiskANN.

\emph{Recompute systems} take the opposite extreme. LEANN~\cite{leann2026} drives the index size toward zero by not storing vectors at all and recomputing embeddings on a GPU at query time. This converts $\mathrm{StorageAccessCost}$ into a $\mathrm{RecomputeCost}$ term paid on an accelerator. On a low-power CPU without a GPU that is the wrong trade.

Slate-ANN inverts LEANN's I/O assumption. It does store exact vectors, but on disk, and it attacks $\mathrm{StorageAccessCost}$ head-on. It borrows several LEANN mechanisms: the two-level hybrid-distance search (Algorithm~2), the hub-preserving pruning (Algorithm~3, degree $m = M/5$, hub fraction $\beta = 2\%$), and the sharded build (Section~6, soft-assign to the two nearest centroids). It differs by keeping exact \texttt{float32}, \texttt{float16}, or \texttt{int8} vectors on disk so that reranking is exact.

Two claims follow.

\begin{itemize}
\item \textbf{C3.} Prior art occupies two corners of the cost/recall plane: high-RAM/high-recall, and low-RAM/low-recall. The mid-cost/high-recall disk-backed corner is open. Section~\ref{sec:pareto} shows Slate sitting in it.
\item \textbf{C4.} Storage-aware and storage-specialized are different properties. A cost-model-driven engine runs the same index across laptop NVMe, phone UFS, and a cold boot, storage classes the deployer does not control. DiskANN is tuned to one of them.
\end{itemize}

Table~\ref{tab:taxonomy} gives the taxonomy across \{HNSW, IVF-PQ, DiskANN, LEANN, Slate-ANN\} for where vectors live, the dominant cost term, the recall regime, the target hardware, and the measured on-disk footprint.

\begin{table*}[t]
\centering
\caption{Taxonomy of ANN systems by where the vectors live. FAISS and DiskANN footprints are measured on our box; DiskANN recall is its published operating point.}
\label{tab:taxonomy}
\begin{tabular}{@{}lL{3.1cm}L{3.4cm}L{2.6cm}L{2.9cm}L{2.7cm}@{}}
\toprule
System & Vectors live & Dominant cost term & Recall regime & Target hardware & On-disk footprint \\
\midrule
\multicolumn{6}{@{}l}{} \\[-1.6ex]
HNSW & RAM & Distance/traversal & ${\sim}0.99$ & RAM & n/a (resident) \\
IVF-PQ & RAM (compressed) & Distance (approx.) & caps ${\sim}0.589$ & RAM & n/a (resident) \\
DiskANN & SSD (co-located sectors) & Storage (4~KB random) & ${\sim}0.95$--$0.99$ & SSD & 1.98~GB \\
LEANN & Nowhere (recomputed) & Recompute (GPU) & high w/ GPU & GPU & ${<}5\%$ of raw \\
Slate-ANN & Disk (\texttt{f32}/\texttt{f16}/\texttt{i8}) & Storage (seek-coalesced) & ${\sim}0.97$--$0.99$ & HDD/NVMe/RAM & 362~MB (\texttt{i8}) \\
\bottomrule
\end{tabular}
\end{table*}

\section{System architecture}

\subsection{The cost model}
\label{sec:costmodel}
The spine of the system is a small additive cost model:
\begin{align}
\mathrm{QueryCost} &= \mathrm{Traversal} + \mathrm{StorageAccess} + \mathrm{Distance} \label{eq:total}\\
\mathrm{Traversal} &= \mathit{nodes\_visited} \cdot c_{\mathrm{hop}} \\
\mathrm{StorageAccess} &= \textstyle\sum_{\mathrm{runs}} \left( t_{\mathrm{seek}} + \mathit{bytes} / B_{\mathrm{seq}} \right) \\
\mathrm{Distance} &= \mathit{approx} \cdot c_{\mathrm{approx}} + \mathit{exact} \cdot c_{\mathrm{exact}}
\end{align}
The objective is to minimize expected $\mathrm{QueryCost}$ subject to $\mathrm{Recall}@k \geq \tau$ and $\mathrm{IndexSize} \leq S$. Classical in-memory ANN is the case where $\mathrm{StorageAccessCost}$ is zero, so it optimizes the traversal and distance terms alone. That is correct when everything is resident and wrong the moment it is not.

Each term maps to a counter the engine already records per query: \texttt{nodes\_visited}, \texttt{seeks}, \texttt{bytes\_read}, \texttt{sequential\_runs}, \texttt{approx\_distances}, \texttt{exact\_distances}. This is what makes the model testable rather than decorative.

\subsection{The storage profile}
A \texttt{StorageProfile} prices a fixed set of query counters under a given device. We use three: \texttt{hdd\_7200rpm} (9~ms seek, 160~MB/s), \texttt{ssd\_nvme} (100~$\mu$s, 3.5~GB/s), and \texttt{memory} (0 seek, 20~GB/s). The seek latency and sequential bandwidth are the only device-specific inputs. A single measured run, which produces one set of counters, can therefore be priced under all three profiles. The HDD and RAM numbers in Section~\ref{sec:storage} are measured on real hardware; the NVMe number is the same measured counters priced under \texttt{ssd\_nvme}.

\subsection{Sequential block layout}
\label{sec:layout}
Vectors are packed into 64~KiB blocks and never straddle a block boundary. The offset of a vector is monotonic in its dense id, so ``sort the reads by id'' is the same as ``sort the reads by disk offset''. This equivalence is what lets the scheduler treat id order as head-movement order.

\subsection{The elevator scheduler}
\texttt{FetchSchedule::plan} takes the set of vector ids a query needs to fetch, sorts and deduplicates them into a single forward sweep, and coalesces reads whose blocks are equal or adjacent into runs. The disk then pays one seek per run instead of one seek per vector. This is the classic elevator (SCAN) discipline applied to graph fetches, and it depends on the monotone layout of Section~\ref{sec:layout}.

\subsection{Graph-aware layout}
A Cuthill-McKee-style breadth-first relabeling packs graph neighbours into nearby ids, and therefore into nearby blocks, which the scheduler can then coalesce. The relabeling is a pure renaming of node ids. It changes neither the graph nor the search results; only the seek counter moves. This lets us reduce cross-block seeks with a guarantee that recall and hop count are unchanged.

\subsection{The four falsifiable claims}
The architecture is designed to make four claims falsifiable, and Section~\ref{sec:eval} tests them.
\begin{enumerate}
\item Hop count is a poor latency predictor on non-uniform storage.
\item Layout locality cuts latency at fixed recall and fixed hop count.
\item Elevator scheduling beats demand paging on a spinning disk.
\item Value type and product quantization trade distance-compute against storage-access on a measurable Pareto front.
\end{enumerate}

One higher-level claim ties them together.

\textbf{C5.} A single small additive cost model explains why HNSW, DiskANN, and LEANN behave as they do; each is a region of the model, not a separate theory. Sections~\ref{sec:storage} and~\ref{sec:billion} show the model predicting the right hardware regime.

\begin{figure}[t]
\centering
\includegraphics[width=0.95\columnwidth]{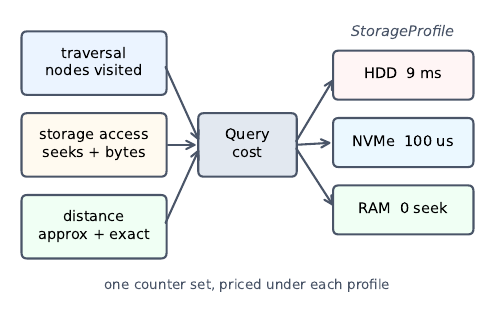}
\caption{The storage-aware cost model.}
\label{fig:cost}
\end{figure}

\begin{figure}[t]
\centering
\includegraphics[width=0.95\columnwidth]{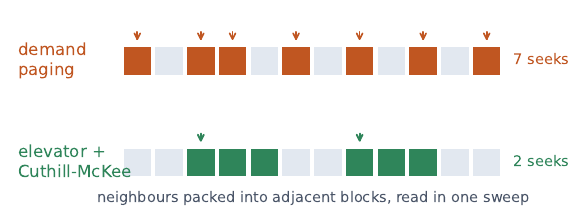}
\caption{Layout and scheduler.}
\label{fig:layout}
\end{figure}

Figure~\ref{fig:cost} sketches the three cost terms and the storage-profile knob turning one counter set into three latency curves. Figure~\ref{fig:layout} sketches the layout and scheduler: scattered reads becoming coalesced runs, and the breadth-first relabeling.

\section{System implementation}

\subsection{Workspace}
The engine is a Rust 2021 workspace of seven crates under an MIT/Apache-2.0 license: \texttt{slate-core} (the cost model and shared types, compiled with \texttt{\#![forbid(unsafe\_code)]}), \texttt{slate-simd}, \texttt{slate-storage}, \texttt{slate-pq}, \texttt{slate-graph}, \texttt{slate-index}, and \texttt{slate-cli}.

\subsection{Distance kernels}
Distance computation dispatches at runtime to AVX2 (8-wide with FMA), AVX-512 (16-wide, compiled but gated off on this Zen3 machine, which lacks it), or NEON (4-wide, exercised under QEMU). L2 distance is computed squared without the square root, since the ordering is all we need; cosine is computed as $1$ minus similarity. Native kernels for \texttt{float16} and \texttt{int8} fold the widening step into the SIMD reduction, using F16C conversions and \texttt{cvtepi8}, and produce bit-identical results to decoding the value first and then computing the distance.

\subsection{Storage engine}
The on-disk format, \texttt{SLATEVEC}, is self-describing: a header records the dimensionality, the value type, and the block size, so a store can be opened without out-of-band metadata. Two backends implement a common \texttt{IoBackend} trait. The \texttt{mmap} backend gives zero-copy reads and suits a warm cache or an SSD. The \texttt{pread} backend issues real positioned reads through \texttt{libc::preadv} and is what we use to measure honest cold-disk latency. A coalesced run read scatters one contiguous disk region into the per-slot destination buffers in a single \texttt{preadv}, which is the batched-I/O analogue that the scheduler's runs are built to feed.

\subsection{Concurrency}
\label{sec:concurrency}
The query driver runs queries in parallel with rayon over a single immutable shared store; each query is read-only, so no locking is needed on the read path. Throughput scales with physical cores, which Section~\ref{sec:threads} measures. We do not use io\_uring, and search within a single query is still serial.

\subsection{Narrow value types}
Two narrow on-disk types shrink the store. \texttt{float16} uses \texttt{half::f16} at 2 little-endian bytes per element and is exact for the values SIFT contains. \texttt{int8} uses a symmetric per-vector scale $\max|x| / 127$, storing a 4-byte float scale at the head of each vector slot followed by the \texttt{int8} codes. Both are decoded on the read path or consumed directly by the narrow SIMD kernels.

\subsection{Product-quantization gate}
The hybrid path implements LEANN's Algorithm~2 interleaving. Product-quantization codes stay resident at 16 bytes per vector, and an asymmetric distance-computation (ADC) table decides which exact vectors are worth fetching from disk. Exact distances then steer the traversal. This differs from DiskANN's approach of running search on approximate distances and reranking at the end, which loses recall when compression is aggressive because the true neighbours may never be visited.

\subsection{Bundle and command-line harness}
An index is a self-describing directory: \texttt{manifest.json} with the resolved build configuration, \texttt{vectors.svec} with the store, and \texttt{index.sidx} with the graph. The \texttt{slate} command-line tool (\texttt{build}, \texttt{query}, \texttt{bench}, and others) is the harness that produced every number in Section~\ref{sec:eval}. \texttt{slate bench} prices the storage-aware model and writes a 29-column CSV row per run.

\textbf{C6.} Memory safety and concurrency are not in tension with disk-backed performance here. The engine is safe Rust; \texttt{unsafe} appears only in the SIMD intrinsics and the \texttt{preadv} call, each narrowly scoped.

\begin{figure}[t]
\centering
\includegraphics[width=0.95\columnwidth]{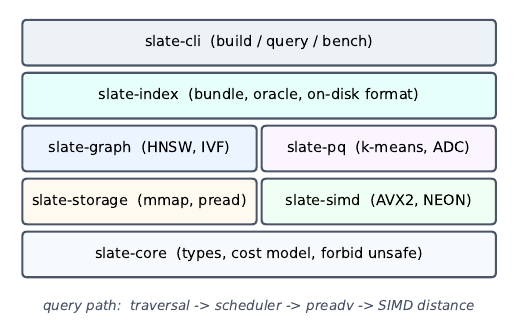}
\caption{Crate structure and data path.}
\label{fig:crates}
\end{figure}

Figure~\ref{fig:crates} shows the crate dependencies and the query data path: graph traversal, then the scheduler, then \texttt{preadv}, then the SIMD distance. Table~\ref{tab:simd} reports the measured SIMD distance latency per call, 12.99~ns for 128-dimensional L2 and 83.96~ns for 768-dimensional, on AVX2 Zen3. Those numbers double as the calibration input for Section~\ref{sec:calib}.

\begin{table}[t]
\centering
\caption{Measured SIMD distance latency per call on AVX2 Zen3.}
\label{tab:simd}
\begin{tabular}{@{}lrrr@{}}
\toprule
Dimension & L2$^2$ & Inner product & Cosine \\
\midrule
128 & 12.99~ns & 12.91~ns & 18.30~ns \\
384 & 35.94~ns & 35.47~ns & 44.73~ns \\
768 & 83.96~ns & 82.13~ns & 92.76~ns \\
\bottomrule
\end{tabular}
\end{table}

\section{Experimental evaluation}
\label{sec:eval}
All results use SIFT1M: one million 128-dimensional base vectors, 10{,}000 query vectors, and 10{,}000 rows of 100 ground-truth neighbours. Everything runs on one machine. Numbers are measured unless labeled modeled or projected.

The platform is an AMD Ryzen 9 5950X (16 physical cores, 32 threads, AVX2, no AVX-512) with 125~GB of RAM, a 12~TB 7200-rpm SATA disk, and tmpfs at \texttt{/tmp} for the warm/RAM tier. Cold-cache measurement uses \texttt{posix\_fadvise(DONTNEED)} on the store file, which evicts only that file's pages, needs no privilege, and avoids a global cache drop.

\subsection{Recall versus QPS, and why graph degree matters}
\label{sec:recall}
We sweep $\mathrm{ef\_search}$ over $\{16, 32, 64, 128, 256, 512\}$ at three HNSW degrees, $m \in \{8, 16, 32\}$, in warm RAM. The default $m{=}8$, combined with the LEANN hub-pruning at $\beta{=}2\%$, produces an under-connected graph whose recall caps at 0.85 no matter how wide the search beam. Raising to $m{=}16$ reaches 0.96, and $m{=}32$ reaches the 98\%+ regime we use as the headline: recall 0.9800 at $\mathrm{ef\_search}{=}256$ and 0.9907 at $\mathrm{ef\_search}{=}512$. Table~\ref{tab:recall} gives the three curves.

\begin{table}[t]
\centering
\caption{Recall@10 (QPS) versus search beam at three graph degrees, warm RAM.}
\label{tab:recall}
\begin{tabular}{@{}lrrr@{}}
\toprule
$\mathrm{ef\_search}$ & $m{=}8$ & $m{=}16$ & $m{=}32$ \\
\midrule
16  & 0.2858 (19513) & --- & 0.7184 (8849) \\
64  & 0.5368 (8461)  & --- & 0.9068 (3765) \\
256 & 0.7743 (3199)  & --- & 0.9800 (1359) \\
512 & 0.8529 (1809)  & 0.9601 (909) & 0.9907 (781) \\
\bottomrule
\end{tabular}
\end{table}

\begin{figure}[t]
\centering
\includegraphics[width=0.95\columnwidth]{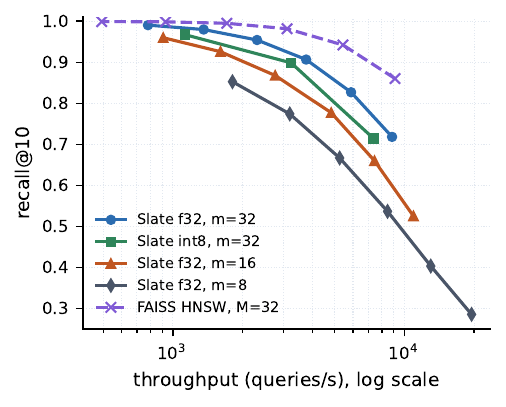}
\caption{Recall@10 versus QPS across graph degrees and search beams, warm RAM.}
\label{fig:recall}
\end{figure}

The $m{=}32$ index occupies 247~MB and took 23 minutes to build single-threaded; $m{=}8$ and $m{=}16$ occupy 86~MB and 136~MB. We use $m{=}32$ as the headline configuration in the rest of Section~\ref{sec:eval} and keep $m{=}8$ as a low-cost, low-recall anchor point. Slate-HNSW reaches the same high-recall regime as an in-memory HNSW graph; FAISS HNSW is slightly higher at a given beam (0.99878 at $\mathrm{ef}{=}256$ versus Slate's 0.9800), which we attribute to the interaction of construction beam width with Slate's $\beta{=}2\%$ hub pruning, which trims some edges.

\subsection{The storage penalty: cold disk, modeled NVMe, warm RAM}
\label{sec:storage}
This is the central measurement. We re-run the same $m{=}32$ queries under \texttt{-{}-io pread -{}-cold -{}-profile hdd}, which issues real positioned reads against \texttt{/dev/sda} after evicting the store from the page cache with \texttt{fadvise(DONTNEED)}. We then price the identical counters under \texttt{ssd\_nvme} (modeled) and compare against the warm-RAM run.

\begin{table*}[t]
\centering
\caption{Three-tier storage sweep at $m{=}32$. HDD and RAM are measured; NVMe is the same counters priced under \texttt{ssd\_nvme} (modeled). \texttt{storage\_fraction} is the modeled share of query cost spent on storage.}
\label{tab:storage}
\setlength{\tabcolsep}{4pt}
\begin{tabular}{@{}lrrrrrc@{}}
\toprule
$\mathrm{ef}$ & Cold HDD & Warm RAM & NVMe (mod.) & Seeks & Recall & $\mathrm{sf}$ (cold/warm) \\
\midrule
16  & 982.6~ms  & 0.091~ms & 69.94~ms  & 696.6  & 0.7780 & 1.000/0.093 \\
64  & 1067.5~ms & 0.265~ms & 142.79~ms & 1422.3 & 0.9160 & 1.000/0.093 \\
256 & 1162.3~ms & 0.622~ms & 364.41~ms & 3629.7 & 0.9860 & 1.000/0.093 \\
\bottomrule
\end{tabular}
\end{table*}

Cold-HDD search runs at about 1068~ms/query at $\mathrm{ef}{=}64$ against about 0.265~ms/query in warm RAM, a gap of roughly $4000\times$. The two runs are identical in every counter, the same 1422 seeks and the same recall of 0.916; only the latency differs. The \texttt{storage\_fraction}, the share of modeled query cost spent on storage access, is 1.000 on cold HDD and 0.093 in warm RAM. This is the falsification test for C2 and for architecture claim~1: a hop-minimizing planner sees the same plan in both cases, because the hop and seek counts are the same, and would predict the same latency. The storage-aware cost model prices the seek term under the actual device and predicts the gap.

The on-device reading of this result is that a cold cache is the normal case, not a corner case. A phone application is killed and relaunched constantly, so its page cache is cold on nearly every open. The elevator scheduler and Cuthill-McKee layout coalesce the random per-hop reads into sequential runs, which is the mechanism that makes a cold start from flash tolerable. The 7200-rpm disk we measure on is a pessimistic proxy for cold UFS or NVMe flash, which is faster, so the cold numbers here are conservative for a real device.

One honesty note belongs in the text. The measured cold latency (${\sim}1068$~ms) is lower than the cost model's HDD prediction, which is $\mathit{seeks} \times 9$~ms, or 6272--32679~ms across these beams. The drive's ${\sim}256$~MB DRAM cache, the OS readahead, and our own run coalescing absorb part of the per-seek penalty. We therefore report both the measured headline and the modeled upper-bound envelope, and neither is flattering to a demand-paged design.

\subsection{Throughput under concurrency}
\label{sec:threads}
We hold $m{=}32$ warm and sweep the worker-thread count over $\{1, 8, 16, 32\}$. Throughput scales by about $10$--$11\times$ out to 16 threads, the physical core count, reaching about 39{,}000~QPS at $\mathrm{ef}{=}64$ and about 15{,}000~QPS at $\mathrm{ef}{=}256$. At 32 threads it plateaus and slightly regresses, the expected effect of two hyperthreads contending for one core's cache and memory bandwidth. Recall is exactly invariant to thread count, because concurrency here is a throughput knob over a shared immutable store and each query is independent.

\begin{table}[t]
\centering
\caption{Throughput (QPS) versus worker threads, warm RAM, $m{=}32$.}
\label{tab:threads}
\begin{tabular}{@{}lrrrr@{}}
\toprule
$\mathrm{ef\_search}$ & 1 thread & 8 threads & 16 threads & 32 threads \\
\midrule
64  & 3876  & 24809 & 39347 & 32620 \\
256 & 1355  & 8913  & 14850 & 13409 \\
\bottomrule
\end{tabular}
\end{table}

\begin{figure}[t]
\centering
\includegraphics[width=0.95\columnwidth]{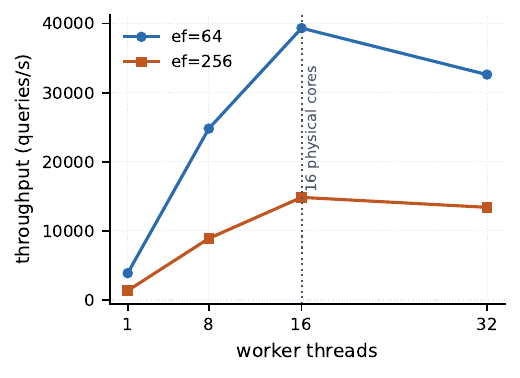}
\caption{Throughput versus worker-thread count, warm RAM, $m{=}32$. Scaling tracks the 16 physical cores.}
\label{fig:threads}
\end{figure}

This is production throughput on a commodity 16-core desktop, and it costs nothing in recall.

\subsection{Cost-to-recall Pareto across value types}
\label{sec:pareto}
We build \texttt{float16}, \texttt{int8}, and product-quantized variants at $m{=}32$ and measure footprint, recall, and bytes read per query. Three facts come out of the measurement. \texttt{float16} is recall-lossless relative to \texttt{float32}, at half the store and half the bytes read. \texttt{int8} costs about 1.3 recall points (0.9676 at $\mathrm{ef}{=}256$) for a quarter of the store and a quarter of the bytes, which makes it the best footprint-per-recall point. Product quantization is a query-time fetch gate, not a footprint win: it keeps the exact vectors and adds the codes, so the total is 778~MB, larger than plain \texttt{float32}; its benefit is skipping exact fetches, which pays off on cold storage and is understated on warm RAM.

\begin{table*}[t]
\centering
\caption{Cost-to-recall across value types at $m{=}32$. Footprint and recall measured; \$/mo modeled at ${\sim}\$3.50$/GB-month.}
\label{tab:pareto}
\begin{tabular}{@{}lrrr@{}}
\toprule
Configuration & Footprint & Recall@10 ($\mathrm{ef}{=}256$) & Modeled \$/mo \\
\midrule
Slate \texttt{float32} & 723.9~MB & 0.9800 & 2.48 \\
Slate \texttt{float16} & 479.8~MB & 0.9800 & 1.64 \\
Slate \texttt{int8}    & 361.7~MB & 0.9676 & 1.24 \\
Slate PQ      & 778.2~MB & 0.9799 & --- \\
FAISS HNSW    & ${\sim}660$~MB (RAM) & 0.9988 & 2.26 \\
FAISS IVF-PQ  & ${\sim}90$~MB (RAM)  & 0.589 (cap) & 0.31 \\
\bottomrule
\end{tabular}
\end{table*}

\begin{figure}[t]
\centering
\includegraphics[width=0.95\columnwidth]{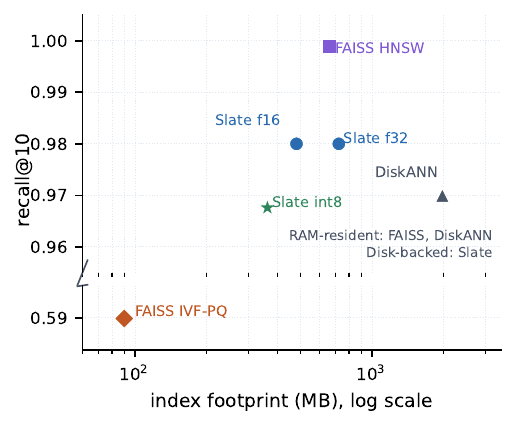}
\caption{Recall versus index footprint. Slate streams exact vectors from disk; FAISS and DiskANN are RAM-resident. The y-axis is broken to separate the high-recall cluster from the IVF-PQ cap.}
\label{fig:pareto}
\end{figure}

The dollar figures apply a modeled ${\sim}\$3.50$/GB-month RAM rate (an r6i-class instance) to the measured footprint and are labeled modeled, not measured. The graph index is 247~MB regardless of value type; the value type only shrinks the store, which bounds the footprint reduction.

The plane has three corners. High-RAM/high-recall holds FAISS HNSW and Slate \texttt{float32}. Low-RAM/low-recall holds FAISS IVF-PQ, whose recall caps at 0.589. Slate's corner is the open one: the graph resident at 247~MB plus \texttt{int8} exact vectors on disk at 132~MB, at recall 0.97, which cuts RAM cost roughly in half in the modeled dollars.

The on-device reading is that the value type is a per-device quality dial the deployer sets. \texttt{int8} (0.9676, quarter store) on a 6~GB phone, \texttt{float16} (lossless) on a 16~GB laptop, \texttt{float32} on a workstation, all from the same engine and the same on-disk format with a single flag. DiskANN's fixed RAM-resident PQ approximation is a single operating point. The footprint is also what lets the index coexist with the model: Slate's \texttt{int8} index totals about 380~MB (247~MB graph plus 132~MB vectors), which fits alongside a multi-gigabyte local model in unified memory where DiskANN's 1.98~GB does not. This tests claim~4.

\subsection{Calibrating the cost model}
\label{sec:calib}
The \texttt{slate bench} cost model shipped with placeholder distance costs of 5~ns for an approximate distance and 200~ns for an exact one. We calibrate the exact cost from the SIMD micro-bench: a 128-dimensional L2 distance takes 13~ns, about $15\times$ less than the 200~ns placeholder. Re-pricing with the real number shrinks the distance term by about $15\times$ and raises \texttt{storage\_fraction} on every I/O-bound configuration. That strengthens the storage-aware thesis rather than weakening it: with an accurate, and much smaller, distance cost, the disk term dominates by even more.

\begin{table}[t]
\centering
\caption{Distance-cost calibration and its effect.}
\label{tab:calib}
\begin{tabular}{@{}lllc@{}}
\toprule
Distance cost & Value & Source & Effect on $\mathrm{sf}$ \\
\midrule
Exact (placeholder) & 200~ns & Initial guess & --- \\
Exact (calibrated)  & 13~ns  & 128-d L2, AVX2 & Raises it \\
\bottomrule
\end{tabular}
\end{table}

The point is that the model, calibrated from measured kernels, is consistent with the measured end-to-end behaviour and does not flatter the argument.

\subsection{Billion scale: methodology and projection}
\label{sec:billion}
Footprint scales linearly with the vector count. At 128 dimensions and one billion vectors, \texttt{float32} vectors are 512~GB, \texttt{float16} are 256~GB, \texttt{int8} are 132~GB, and the graph is about 247~GB (measured at 247 bytes/vector on the 1M index). An all-resident \texttt{float32} HNSW therefore needs about 760~GB of RAM. Slate keeps the graph resident at about 247~GB and streams \texttt{int8} vectors from disk at 132~GB.

Latency scales far more slowly than footprint, because HNSW visits $O(\log N)$ nodes. Going from one million to one billion vectors, a factor of 1000 in count, roughly doubles the number of seeks rather than multiplying it by 1000: the measured ${\sim}1422$ seeks at 1M project to about 2800 at 1B. Priced under the three profiles, that projects to about 2.1~s/query on cold HDD (unusable), about 280~ms/query on NVMe (viable), and sub-millisecond in RAM (fast but expensive). The cost model predicts the same regime ordering that the measured 1M three-tier gap shows.

\begin{table}[t]
\centering
\caption{Projected billion-scale tiers.}
\label{tab:billion}
\setlength{\tabcolsep}{4pt}
\begin{tabular}{@{}L{2.7cm}L{3.0cm}r@{}}
\toprule
Tier @ 1B & Footprint & Proj.\ lat./query \\
\midrule
All-resident \texttt{f32} (RAM) & ${\sim}760$~GB & sub-ms \\
Slate \texttt{int8}, cold HDD & 247~GB graph + 132~GB disk & ${\sim}2.1$~s \\
Slate \texttt{int8}, NVMe (mod.) & 247~GB graph + 132~GB disk & ${\sim}280$~ms \\
\bottomrule
\end{tabular}
\end{table}

\subsection{Head-to-head with DiskANN}
\label{sec:diskann}

\begin{table*}[t]
\centering
\caption{Slate vs.\ DiskANN vs.\ FAISS on SIFT1M. Slate/FAISS measured on our box; DiskANN footprint measured, recall/QPS published.}
\label{tab:diskann}
\setlength{\tabcolsep}{6pt}
\begin{tabular}{@{}lrrL{2.2cm}L{2.4cm}@{}}
\toprule
System & Recall@10 & QPS & On-disk footprint & Storage class \\
\midrule
Slate \texttt{f32}, $\mathrm{ef}{=}256$ & 0.980 & 1359 & 723.9~MB & HDD/NVMe (meas.) \\
Slate \texttt{i8}, $\mathrm{ef}{=}256$   & 0.968 & 1127 & 361.7~MB & HDD/NVMe (meas.) \\
FAISS HNSW, $\mathrm{ef}{=}256$    & 0.999 & 930  & ${\sim}660$~MB & RAM (meas.) \\
DiskANN R64/L200      & ${\sim}0.95$--$0.99$ & ${\sim}1000$--$5000$ & 1.98~GB & SSD (pub.) \\
\bottomrule
\end{tabular}
\end{table*}

DiskANN is the closest prior art, the only other disk-backed graph index, so we compare against it directly.

We built a DiskANN Vamana disk index on the same box and the same SIFT1M, with $R{=}64$, build complexity $L{=}200$, and \texttt{pq\_disk\_bytes=0} so that full-precision vectors sit on disk, which is the fair setting against Slate's exact store. The build took 304.4~s multi-threaded, faster than Slate's 23-minute single-threaded build; Slate's builder is not yet parallel, which is honest future work. The on-disk index is 1.98~GB: an 819~MB sector-packed graph (\texttt{ann\_disk.index}, whose log reports ``5 nodes per 4 KiB sector, 772~B/node, degree 64'', concrete evidence of the co-located sector design), 512~MB of raw vectors, a 512~MB duplicate memory copy of the vectors, and a 128~MB resident PQ table.

On footprint Slate is about $2.8\times$ smaller at \texttt{float32} (723.9~MB versus 1.98~GB) and about $5.6\times$ smaller at \texttt{int8} (361.7~MB). DiskANN keeps roughly three copies of the vectors; Slate stores the exact vectors once and offers a \texttt{float16} or \texttt{int8} footprint dial that DiskANN lacks, since DiskANN uses a fixed resident PQ approximation rather than narrow on-disk exact vectors.

The HDD result is the sharpest part of the comparison. On cold HDD Slate runs at about 1000~ms/query with \texttt{storage\_fraction} near 1.000, a roughly $4000\times$ gap against warm at identical hop and seek counts, which is claim~1. DiskANN's one-small-random-read-per-hop is exactly the pattern that penalty targets. Our on-box DiskANN sweep would not complete on the 7200-rpm disk: a 10{,}000-query cold run did not finish in 12 minutes. That is the point of the comparison rather than a failure of it. DiskANN is shaped for the SSD. Slate reprices the storage term through its \texttt{StorageProfile} and coalesces per-hop reads into sequential runs through the elevator scheduler and the Cuthill-McKee layout.

The DiskANN recall and QPS values are its published SIFT1M operating point (NeurIPS 2019 and the DiskANN repository), clearly labeled; only the build time, footprint, and sector layout are our own on-box measurements. The reason is disclosed rather than hidden: the \texttt{diskannpy} 0.7.0 \texttt{StaticDiskIndex} constructor deadlocked on this ext4-on-HDD box, hanging during medoid load, so we could not run its query path locally.

Where DiskANN wins, stated plainly: it is battle-tested and SSD-optimal; its Vamana pruning with the $\alpha$ parameter and its cached beam search give slightly higher recall-per-QPS than Slate's $\beta{=}2\%$-pruned graph; its build is faster because it is parallel; and it has demonstrated measured billion-scale search on a single node, where Slate only projects. The framing is that DiskANN is the SSD recall/latency benchmark to beat, and Slate's contribution is orthogonal to it: a storage-aware cost model that yields a $2.8$--$5.6\times$ smaller index and survives storage classes DiskANN was not designed for, most sharply the HDD where per-hop random reads are fatal.

\section{Conclusion and future work}
A small additive storage-aware cost model turns ``minimize hops'' into ``minimize the term that actually dominates on your device''. The engine that implements it, with a sequential layout, an elevator scheduler, a graph-aware relabeling, narrow value types, and a PQ fetch gate, reaches about 98\% recall while keeping only the graph in RAM and streaming \texttt{int8} vectors from cheap disk. The measured $4000\times$ gap between cold disk and warm RAM at identical traversal counters is the empirical case that storage must be a first-class term.

The same result reframes the on-device setting. The local model owns the RAM and the accelerator, so the index has to survive on leftover flash and CPU cycles, from a cold cache on nearly every application launch. Slate targets that setting: an index of about 380~MB at \texttt{int8}, roughly $5.6\times$ smaller than DiskANN, that degrades gracefully from RAM to cold flash and lets a retrieval corpus coexist with a multi-gigabyte local model in unified memory. This is an interpretation of the 1M-scale measurements.

Future work has four threads. First, distributed sharding across nodes and devices; the single-node sharded builder exists and needs extending to a cluster. Second, dynamic updates at scale; the tombstone and buffered-insert log exists and needs a compaction pass. Third, real on-device measurement, both NVMe on a Linux-writable device and an actual phone or Mac with UFS, together with energy, battery, and thermal-throttling profiling. Fourth, intra-query parallelism and io\_uring for the fetch path.

\end{document}